\documentclass[a4paper]{article}
\usepackage[margin=3cm]{geometry}

\usepackage{graphicx} 
\usepackage{subcaption} 
\usepackage{amsmath}
\usepackage{amssymb}
\usepackage{xcolor}
\usepackage{authblk}

\title{Obstacle Shape Optimization with Differentiable Voronoi Mesher}

\author[1]{Nikolay Yavich\thanks{Corresponding author, \texttt{nbyavich@gmail.com}}}
\author[1]{Viacheslav Naumov}
\author[1]{Alexander Ryabov}
\author[1,2]{Evgeny Burnaev}
\author[1]{Vladimir Vanovskiy}

\affil[1]{Artificial Intelligence Center, Skolkovo Institute of Science and Technology, 121205 Moscow, Russia}
\affil[2]{Learnable Intelligence Group, Autonomous Non-Profit Organization Artificial Intelligence Research Institute (AIRI), 105064 Moscow, Russia}

\begin{document}

\maketitle

\begin{abstract}
We present a fully differentiable framework for obstacle shape optimization in fluid flow, integrating mesh generation, discrete system assembly, sparse linear solving, and drag evaluation into an end-to-end differentiable pipeline. Coupling this architecture with Voronoi meshes, finite-volume discretization, and L-BFGS optimization yields a highly reliable solver. Numerical experiments with Stokes flow confirm that the method converges consistently
for different shape initializations.
\end{abstract}

\section{Introduction}





Shape optimization governed by fluid flow has a long history, dating back to the early developments of optimal control theory and numerical fluid mechanics. One of the classical problems in this field is the determination of a body shape that minimizes hydrodynamic drag under prescribed constraints. An early contribution was made by Pironneau, who derived first-order optimality conditions for the minimum-drag problem in Stokes flow \cite{Pironneau1973}. Subsequently, Bourot demonstrated the numerical computation of an optimal body profile in Stokes flow, providing an early example of computational shape optimization for fluid mechanics \cite{Bourot1974}. Since then, shape optimization has evolved into an important component of computational engineering, particularly with the development of computational fluid dynamics (CFD), numerical optimization algorithms, and high-performance computing.

Today, simulation-based shape optimization is of considerable interest in several engineering industries, including automotive, aerospace, shipbuilding, and space engineering. In the automotive industry, aerodynamic optimization can reduce drag and consequently improve vehicle energy efficiency. In aerospace engineering, the optimization of wings, airfoils, engine components, and entire aerodynamic configurations is essential for improving lift-to-drag ratios, reducing fuel consumption, and satisfying increasingly demanding performance requirements. Similar considerations arise in the design of marine vessels, where hydrodynamic resistance directly influences propulsion efficiency, as well as in turbomachinery, where optimized blade geometries can improve aerodynamic and thermodynamic performance. In these applications, the objective is generally to identify a geometry that optimizes one or several performance measures while satisfying geometric, structural, manufacturing, and operational constraints.

Mathematically, a fluid-flow shape optimization problem can be formulated as the minimization of an objective functional depending on the computational domain and the solution of the governing equations, $L(\Omega,\mathbf{U},P)$.
A fundamental difficulty in such problems is the representation of the unknown geometry and the associated modification of the computational domain during the optimization process. Several approaches have been developed to address this issue. One widely used strategy is \textit{parametric shape optimization}, in which the geometry is described by a finite-dimensional vector of design variables, $\boldsymbol{q}$.
These variables may represent control-point coordinates, geometric dimensions, surface displacements, or coefficients of analytical basis functions. The original infinite-dimensional optimization problem is then transformed into a finite-dimensional constrained optimization problem.

Common parameterization techniques include polynomial and spline representations, Bézier curves, B-splines, and non-uniform rational B-splines (NURBS). In particular, CAD-based parameterizations are attractive for industrial applications because they preserve a direct connection between the optimized geometry and the engineering design process. Xu et al. \cite{Xu2013} demonstrated a CAD-based CFD shape optimization approach in which NURBS control points serve as design variables and the sensitivities of the complete design process are computed using automatic differentiation.

Although parametric methods provide an efficient and convenient representation of geometries, the choice of parameterization has a significant influence on the optimization result. A small number of design variables leads to a relatively low-dimensional optimization problem and can improve robustness, but may restrict the range of geometries that can be explored. Conversely, a large number of design variables provides greater geometric flexibility but increases the complexity of the optimization problem and may introduce undesirable geometric oscillations or ill-conditioning.

Alternative approaches include free-form deformation, in which a surrounding control lattice is used to deform the geometry; boundary-based methods, in which the surface itself is represented by a set of design variables; and level-set methods, in which the geometry is implicitly described by a scalar function. The latter are particularly useful when substantial geometric changes or topological modifications are required. Density-based and topology optimization methods provide another alternative by distributing a design field throughout a fixed computational domain, thereby allowing the formation or removal of material regions. These approaches can also be combined with conventional shape optimization, for example by first identifying a suitable topology and subsequently refining its boundaries using a CAD-compatible parameterization. General discussions of these approaches and their mathematical foundations can be found in \cite{Allaire2021,Alexandersen2020}.

Once the geometry has been parameterized, an optimization algorithm must be selected. Broadly, optimization algorithms can be divided into gradient-free and gradient-based approaches. Gradient-free methods, including genetic algorithms, evolutionary strategies, particle swarm optimization, and Bayesian optimization, do not require explicit derivatives of the objective function. They can be useful for highly nonlinear, non-smooth, or multimodal optimization problems and are relatively straightforward to combine with existing CFD solvers. However, their computational cost can become prohibitive when each objective-function evaluation requires an expensive three-dimensional CFD simulation, particularly when the number of design variables is large.

Gradient-based methods exploit the sensitivity of the objective function with respect to the design variables. Algorithms such as steepest descent, conjugate gradients, sequential quadratic programming, and quasi-Newton methods can provide substantially faster convergence when sufficiently accurate gradients are available. The central computational challenge is therefore the efficient evaluation of the gradient, $\nabla_q L$.
Finite-difference approximations are conceptually simple but require additional flow simulations for each design variable, making them expensive for high-dimensional problems. This motivates the use of sensitivity analysis based on direct and adjoint methods.

The adjoint method is particularly attractive for CFD-based shape optimization because its computational cost is largely independent of the number of design variables. In the direct sensitivity approach, the governing equations are differentiated with respect to each design variable, resulting in a separate sensitivity problem for every parameter. In contrast, the adjoint approach introduces an auxiliary adjoint variable and transfers the dependence on the flow solution into an adjoint equation. Consequently, for a single scalar objective function, one adjoint solution can provide sensitivities with respect to a large number of design variables. This property makes adjoint-based optimization particularly suitable for industrial problems involving complex three-dimensional geometries.

Two principal formulations of the adjoint method are commonly distinguished: the continuous adjoint and the discrete adjoint. In the continuous approach, the governing differential equations are first subjected to an adjoint analysis, and the resulting adjoint equations are subsequently discretized. In the discrete approach, the numerical discretization of the governing equations is considered first, and the adjoint equations are derived from the resulting discrete system. While both approaches have important applications, the discrete adjoint has the advantage of being mathematically consistent with the underlying numerical discretization, provided that the discrete equations and their derivatives are implemented consistently. Reviews of sensitivity analysis and adjoint methods for aerodynamic optimization are provided by Martins and Hwang \cite{MartinsHwang2013} and Nadarajah and Jameson \cite{NadarajahJameson2007}.

Despite their advantages, the derivation and implementation of adjoint equations become considerably more involved when the computational domain changes during optimization. In a typical body-fitted CFD approach, modifying the shape requires updating the computational mesh. The complete numerical simulation can therefore be viewed as a sequence of coupled operations:
\[
\boldsymbol{q}
\longrightarrow
\mathbf{X}(\boldsymbol{q})
\longrightarrow
\mathbf{U}(\boldsymbol{q}) \& P(\boldsymbol{q})
\longrightarrow
L(\boldsymbol{q}),
\]
where \(\mathbf{X}\) denotes the mesh coordinates and \(\mathbf{U}\) represents the discrete flow solution. The total derivative of the objective function must account for all dependencies, including the influence of the design variables on the mesh and, through the mesh, on the numerical solution:
\[
\frac{\mathrm{d}L}{\mathrm{d}\boldsymbol{q}}
=
\frac{\partial L}{\partial\boldsymbol{q}}
+
\frac{\partial L}{\partial\mathbf{U}}
\frac{\mathrm{d}\mathbf{U}}{\mathrm{d}\boldsymbol{q}}
+
\frac{\partial L}{\partial P}
\frac{\mathrm{d}P}{\mathrm{d}\boldsymbol{q}}
.
\]
The dependence of the discrete flow solution on the design variables is itself mediated by the mesh coordinates and the discretized governing equations. Thus, the sensitivity calculation must consistently account for the geometry parameterization, mesh deformation, changes in the discrete operators, and the flow solution.

This introduces several difficulties. First, the mesh deformation procedure must be differentiated with respect to the design variables. Second, the discretized governing equations depend explicitly on the mesh coordinates through cell volumes, face areas, metric terms, and interpolation operators. Third, large geometric changes may result in deteriorating mesh quality, requiring remeshing or mesh adaptation. In the latter case, the numerical relationship between successive meshes may not be smooth, and conventional differentiation through the mesh-generation procedure may become difficult or even undefined. Furthermore, deriving a continuous adjoint for a problem involving moving boundaries and mesh deformation requires careful treatment of the domain dependence of the differential operators and boundary conditions. Consequently, the development of a complete and consistent adjoint formulation for the entire shape optimization pipeline can be a substantial undertaking.

Automatic differentiation (AD) offers an attractive possibility for addressing some of these difficulties. Unlike finite differences, AD does not approximate derivatives by evaluating the numerical model at perturbed parameter values. Instead, it applies the chain rule to the elementary operations of the computational algorithm, providing derivatives that are accurate up to floating-point arithmetic. In the context of CFD, AD can be used to generate tangent-linear or adjoint code from an existing flow solver, substantially reducing the manual effort required to derive and implement discrete sensitivities.

Several studies have demonstrated the potential of AD for the development of adjoint CFD solvers. Duta and Giles \cite{DutaGiles2006} investigated the use of automatic differentiation for generating adjoint CFD codes. Mader et al. \cite{Mader2008} introduced the ADjoint methodology, in which AD is applied selectively to generate the derivative information required by a discrete adjoint solver. This approach was demonstrated using three-dimensional CFD solvers, including a cell-centred Euler solver and a multi-block, vertex-centred magnetohydrodynamics solver. Similarly, Hascoët et al. \cite{Hascoet2008} presented a framework for adjoint-based shape design and error control, using AD to derive adjoint information from numerical simulation codes.

Of particular relevance to shape optimization is the work of Xu et al. \cite{Xu2013}, who applied automatic differentiation to the complete CAD-based design process, including NURBS geometry deformation and the discrete adjoint CFD solver on hexahedral grids. More recently, an AD-based discrete adjoint methodology for compressible Reynolds-averaged Navier--Stokes equations on unstructured tetrahedral meshes was presented by \cite{ADUnstructured2017}. The proposed framework explicitly incorporates the parameterization, mesh deformation, flow solution, and objective-function evaluation into the sensitivity analysis. These developments demonstrate that AD-based adjoint techniques are not restricted to a particular mesh topology and can be applied to structured, multi-block, and unstructured discretizations.

An important distinction, however, is that automatic differentiation does not eliminate the mathematical and numerical difficulties associated with changing computational domains. AD differentiates the implemented computational algorithm; therefore, the resulting derivatives are only as complete and consistent as the differentiated operations. If mesh deformation is excluded from the differentiated computational graph, its contribution to the total shape sensitivity will also be excluded. Similarly, remeshing, changes in mesh connectivity, and discrete changes in boundary representations can introduce non-differentiable operations. Consequently, the successful application of AD to shape optimization requires a differentiable representation of the geometry and a consistent treatment of mesh deformation and the discrete flow equations.

In this work, we present a fully differentiable pipeline that features mesh generation, discrete system assembly, sparse
linear solving, and drag evaluation. We further couple this pipeline with a minimization routine to obtain a robust optimization framework.

\section{Problem Formulation}

\subsection{Continuous Problem}
\label{sec:ns_darcy}

\begin{figure}[htbp]
    \centering
    \includegraphics[width=\textwidth]{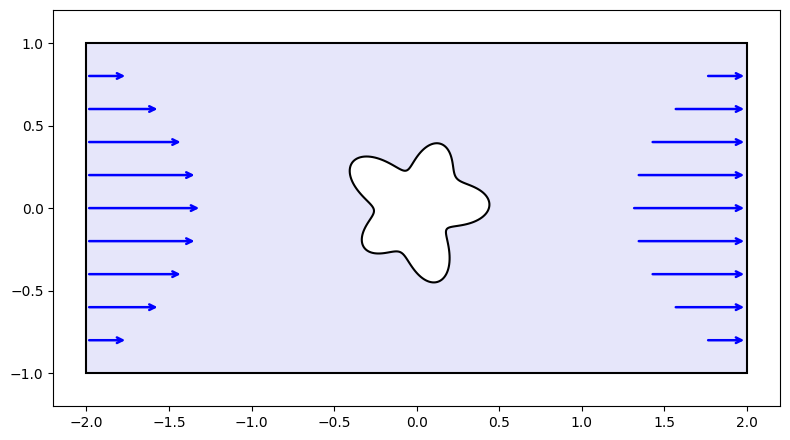}
    \caption{Modelling domain with an obstacle and parabolic inflow and outflow boundary conditions.}
    \label{fig:domain}
\end{figure}

We consider a modelling domain $\Omega$, Figure~\ref{fig:domain}.
The standard way to model an obstacle is to eliminate it 
from the modelling domain and complete its boundary with no-slip boundary condition.
In this work, we follow another approach. We assume the obstacle
filled with a weakly permeable porous material. The flow is
described by the Stokes--Darcy equations, in which
the classical  Stokes equations are augmented by a
linear resistance term accounting for the momentum loss
inside the porous medium. Thus, 
the governing equations are given by
\begin{equation}
\begin{aligned}
- \mu \Delta \mathbf{U}
+ \alpha(\mathbf{x})\mathbf{U}
+ \nabla P &= \mathbf{0} \quad \text{in} \quad \Omega,
\\
\nabla \cdot \mathbf{U} &= 0,
\end{aligned}
\label{eq:ns}
\end{equation}
where $\mathbf{U}$ denotes the velocity field, $P$ is the
pressure, $\mu$ is the dynamic viscosity, and
$\alpha(\mathbf{x})$ is the local resistance coefficient
associated with the porous material.
The Darcy term
$\alpha(\mathbf{x})\mathbf{U}$ represents the momentum
resistance exerted by the porous medium.
The equations are supplemented with Dirichlet conditions for the velocity on the domain boundary, $\mathbf{U}=\mathbf{U}_0$.
We assume that the obstacle is star-shaped and its boundary is
described in polar coordinates as $r(\theta)$.

To quantify the hydrodynamic resistance experienced by
the obstacle, we consider the drag force in the
streamwise direction. The Cauchy stress tensor for a
Newtonian incompressible fluid is defined as
\begin{equation}
\boldsymbol{\sigma}
=
\mu\left(
\nabla\mathbf{U}
+
\nabla\mathbf{U}^{T}
\right)
-
P\mathbf{I},
\label{eq:stress}
\end{equation}
where $\mathbf{I}$ is the identity tensor. The drag force
exerted by the fluid on the obstacle boundary $\Gamma$
is then defined as
\begin{equation}
F_D
=
-\int_{\Gamma}
(\boldsymbol{\sigma}\cdot\mathbf{n})
\cdot\mathbf{e}_x\,dS,
\label{eq:drag_force}
\end{equation}
where $\mathbf{n}$ denotes the outward unit normal to
the fluid domain on the obstacle boundary and
$\mathbf{e}_x$ is the unit vector in the streamwise
direction. The minus sign accounts for the fact that
the normal to the fluid domain points into the obstacle.

Finally, the drag force is normalized to obtain the
dimensionless drag coefficient,
\begin{equation}
C_D
=
\frac{2F_D}
{\rho U_{\mathrm{mean}}^2 d},
\label{eq:c_d}
\end{equation}
where $\rho$ is the fluid density, $U_{\mathrm{mean}}$
is the prescribed mean inlet velocity, and $d$ is a
characteristic length of the obstacle. 

The drag coefficient $L(\mathbf{q})=C_D(\mathbf{q})$ is used as the objective
functional in the subsequent shape optimization problem.
The objective is to determine an optimal obstacle
geometry that minimizes the hydrodynamic resistance,
while satisfying the governing flow equations and
prescribed geometric constraints.

\subsection{Discrete Problem}

The continuous problem \eqref{eq:ns} can be discretized in several ways, such as using finite elements, boundary elements, or staggered or co-located finite volumes. We proceed with co-located finite volumes because they combine conservation, geometrical flexibility, and economical matrix assembly, as well as a straightforward extension to the 3D case. The discrete problem reads as follows:
%
%
\begin{equation}
\begin{pmatrix}
\mu L + D & 0  & B_x^T \\
0 & \mu L + D   & B_y^T \\
B_x & B_y & S
\end{pmatrix}
\cdot
\begin{pmatrix}
u_x \\
u_y \\
p
\end{pmatrix}
=
\begin{pmatrix}
f_1 \\
f_2 \\
f_3
\end{pmatrix}
\label{eq:fv_system}
\end{equation}
Here, \(L\) is the negative Laplacian matrix, \(D\) is the diagonal matrix representing the resistance exerted by the porous medium, \((B_x, B_y)\) is the discrete divergence operator, and \(S\) is a stabilization matrix (or stabilizer). The right-hand side is determined by the boundary data.

\clearpage
\newpage
\section{Differentiable Pipeline Implementation}

We implemented our pipeline with PyTorch. It is based on the next steps:

\begin{itemize}
\item \textbf{Generation of the cloud point following obstacle shape and resolution considerations.}
The point cloud around the star-shaped curve \(r(\theta)\) is built from three nested regions: a thin band of geometrically spaced normal columns near the boundary, graded polar rings scaled by \(r(\theta)\) that transition smoothly outward and inward, and fixed coarse background points beyond an enlarged boundary. Each point is flagged as inside or outside while overlapping or folded points are filtered out without gradient tracking, leaving the band and ring coordinates smoothly differentiable with respect to the shape parameters via \(r(\theta)\) and its derivative.

\item \textbf{Voronoi grid generation.}
The Voronoi tessellation is constructed using the method of \cite{diffvoronoi}, which provides an auto-differentiable formulation of the Voronoi diagram. This approach enables gradients to pass directly through the tessellation process, yielding a complete set of differentiable Voronoi geometric parameters. In our pipeline, the generator positions are smooth functions of the shape parameters, and the differentiable Voronoi algorithm ensures that the resulting mesh geometry—including cell areas, edge lengths, and connectivity-derived quantities—remains differentiable with respect to these generators. Consequently, this step acts as an active node in the computational graph, allowing gradients from the objective function to backpropagate directly to the shape parameters without relying on finite differences or non-differentiable remeshing.


\item \textbf{Solution of the large sparse linear system.}
Current PyTorch functionality in handling sparse matrices is quite limited. We earlier implemented and tested a custom autograd function
to alow gradient flow through sparse matrix constrains, 
\cite{yavich2026AI4x,yavich2026arxiv}. This differentiable solver is applied to system, \eqref{eq:fv_system}

\item \textbf{Objective function value calculation.}
The objective functional is calculated following \eqref{eq:drag_force} and \eqref{eq:c_d}.

\end{itemize}

\begin{figure}[htbp]
    \centering
    \includegraphics[width=\textwidth]{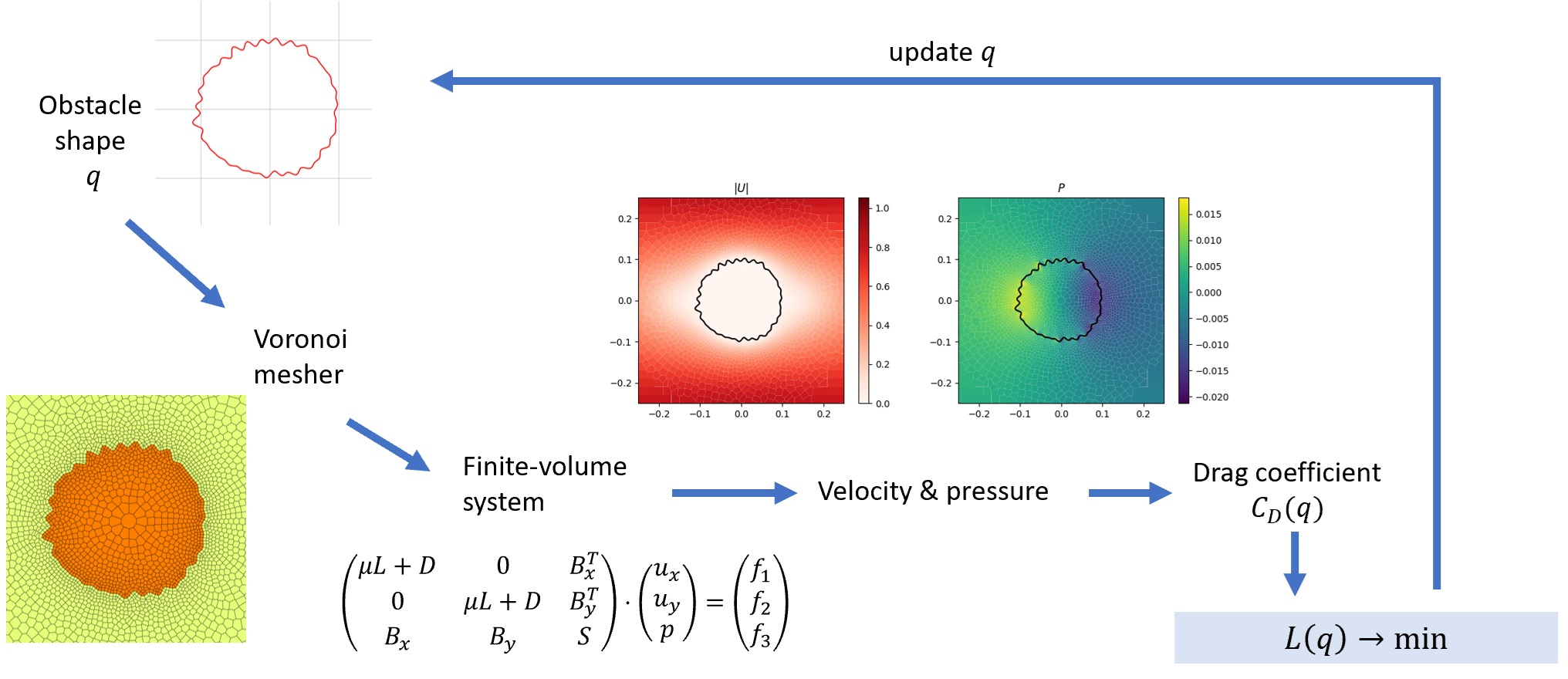}
    \caption{Whole computational pipeline}
    \label{fig:diff_pipeline}
\end{figure}

The whole computational pipeline is illustrated in Figure~\ref{fig:diff_pipeline}.

\clearpage
\newpage

\section{Numerical Examples}

We validated our finite-volume implementation results versus finite-element
implementation. This is presented in Appendix~\ref{sec:accuarcy}.
The next Section presents our results on obstacle shape optimization due to Stokes flow. 

\subsection{Shape Optimization of Obstacles in Stokes Flow}
\label{sec:stokes_opt}

The geometry of the external domain,
the fluid properties, and boundary conditions are describe in Appendix~\ref{sec:accuarcy}.

We assume that the obstacle is centered at the origin.
The obstacle boundary is parametrized in polar coordinates as
follows:
\begin{equation}
r(q, \varphi) = \frac{\sqrt{S_0}}{\sqrt{\pi\left(1 + \frac{1}{2}\|q\|^2\right)}} \left( 1 + \sum_{k=1}^{n} (q_k \cos(k\varphi) + q_{k+n}\sin(k\varphi)) \right)
\label{eq:r_phi}
\end{equation}
where $n\geq 1$ and $q\in\mathbb{R}^{2n}$ is the vector of shape
parameters. In particular, $q=0$ corresponds to a circular obstacle. The area of the resulting obstacle is constant and equal to $S_0$
for any $q$. This was achieved by normalization. 

We formulate the shape optimization problem as the minimization of
the drag coefficient with respect to the shape parameters:
\begin{equation}
L(q)=C_D(q).
\label{eq:cd_loss}
\end{equation}
%
%
%

\begin{figure}[htbp]
    \centering
    \includegraphics[width=\textwidth]{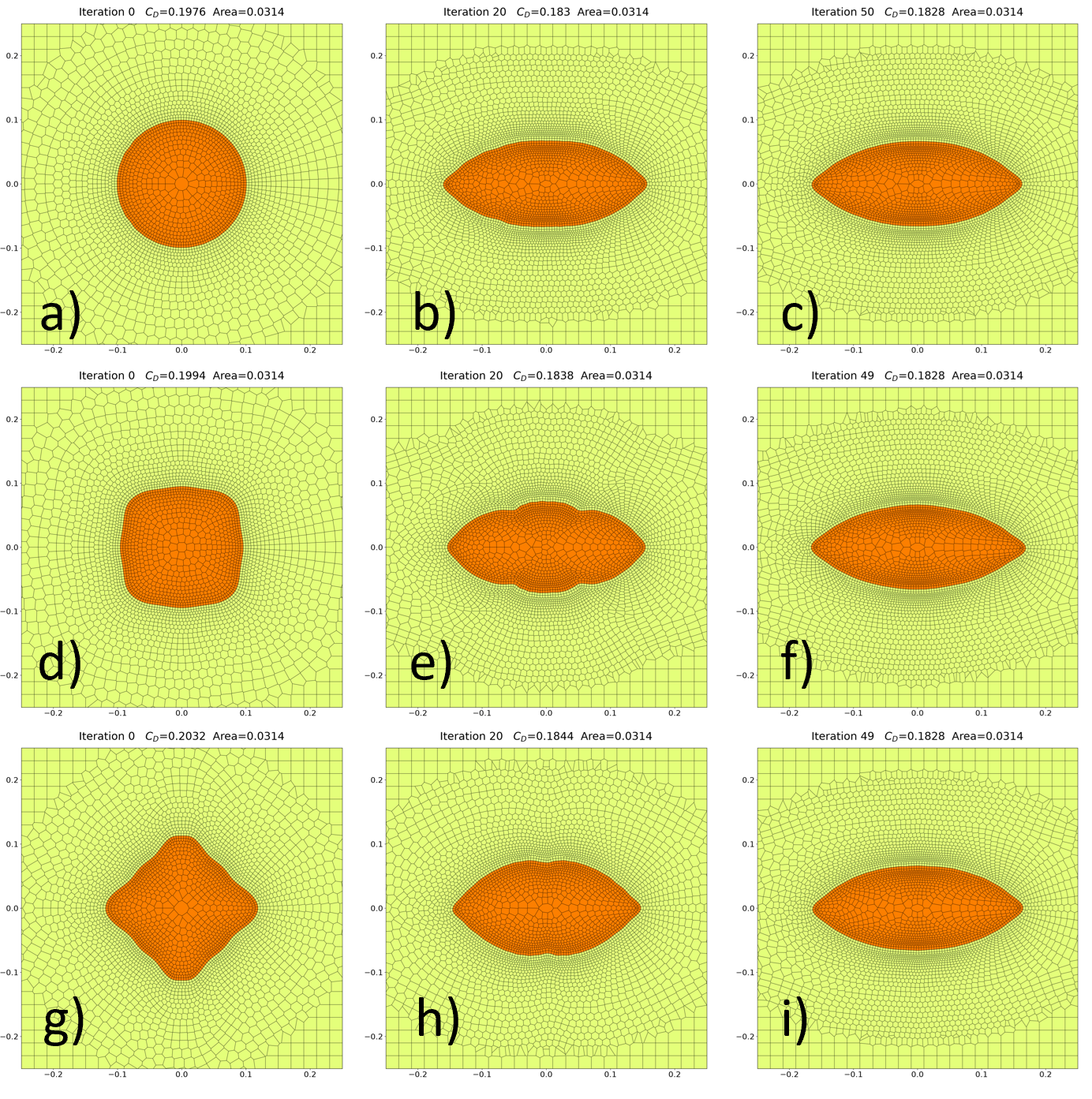}
    \caption{Initial (iteration 0), a), d), g), 
             intermediate (iteration 20), b), e), h) and 
             final (iteration 49), c), f), i),  
    obstacle shapes for three runs, starting from obstacles with
   different initial shapes (disk, square, rhombus).}
    \label{fig:stokes_three_runs}
\end{figure}

We consider three optimization runs, starting from obstacles with
different initial geometries. The first initial shape is a disk
(Fig.~\ref{fig:stokes_three_runs}(a)), the second is a square
(Fig.~\ref{fig:stokes_three_runs}(d)), and the third is a rhombus
(Fig.~\ref{fig:stokes_three_runs}(g)). In all three cases, we use
$n=32$ Fourier modes, which results in a somewhat smooth representation of
the obstacle boundary. The initial obstacle sizes are chosen such
that all the three have the same area, $S_0=0.0314$.

\begin{figure}[htbp]
    \centering
    \includegraphics[width=0.5\textwidth]{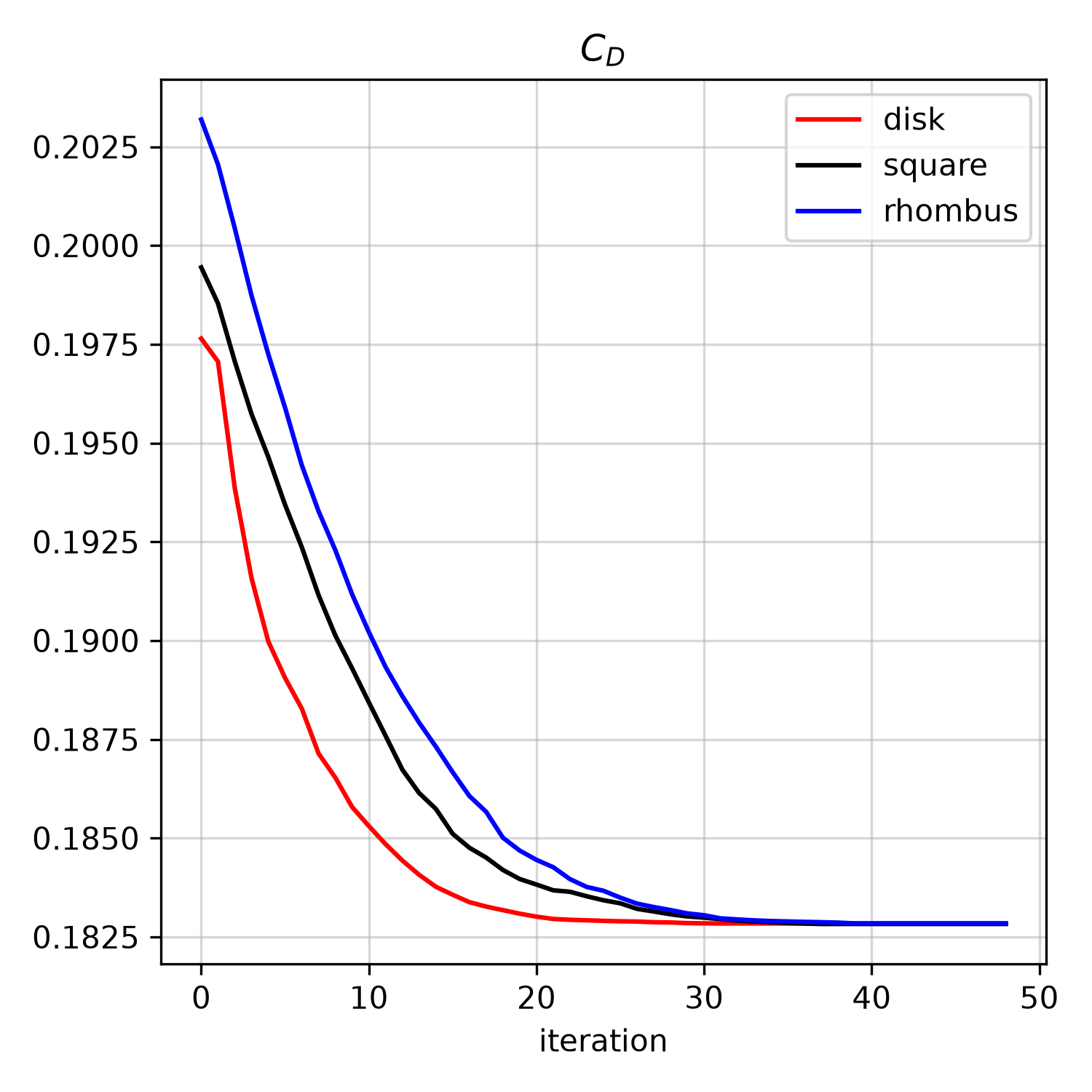}
    \caption{Evolution of the drag coefficient, $C_D$,  throughout minimization for three runs, starting from obstacles with
   different initial geometries (disk, square, rhombus).}
    \label{fig:stokes_cd_area}
\end{figure}

The optimization is performed for 50 iterations using the L-BFGS
optimizer. The intermediate shapes are shown in
Fig.~\ref{fig:stokes_three_runs}(b), (e), and (h), while the final
optimized shapes are presented in
Fig.~\ref{fig:stokes_three_runs}(c), (f), and (i). The corresponding
evolution of the drag coefficient and relative area mismatch is
shown in Fig.~\ref{fig:stokes_cd_area}.

In all three optimization runs, the objective function decreases
monotonically throughout the iterations. Remarkably, despite
starting from substantially different initial geometries, all
three runs converge towards the same rugby-ball-shaped
obstacle with $C_D=0.1828$, as illustrated in
Fig.~\ref{fig:stokes_three_runs}(c), (f), and (i). This observation
suggests that the optimization algorithm exhibits 
robustness with respect to the choice of initial geometry. 

To provide a quantitative comparison against published results, we consider the work \cite{Hinton2026}, who also computed minimum-drag profiles of fixed area in a two-dimensional Poiseuille channel. Whereas they reported a thickness-to-length ratio of 0.4025, our calculations yielded a value of 0.3955 across all three cases. 
We can thus conclude 
that our results align closely with theoretical benchmarks.

\section{Conclusion}

In this work, we demonstrated how obstacle shape optimization in fluid flow can be implemented using a fully differentiable pipeline encompassing mesh generation, discrete system assembly, sparse linear solving, and drag evaluation. By coupling this pipeline with L-BFGS minimization, we achieved a robust optimization framework. Furthermore, we verified that the optimal obstacle shape obtained under Stokes flow is invariant across multiple initial guesses.

Next, we will extend this framework to laminar Navier–Stokes flow. Because the governing equations are nonlinear in this regime, custom backpropagation techniques—such as implicit differentiation or checkpointing—will be required to manage the size of the computational graph. Additionally, reduced flow stability at higher Reynolds numbers will introduce further modeling challenges.

Our meshing, modelling, and minimization methodologies extend directly to 3D geometries, and we plan to evaluate their performance on complex examples in future work.

\clearpage
\newpage

\bibliographystyle{abbrv}
\bibliography{my_books}

\appendix
\section{Accuracy Validation}
\label{sec:accuarcy}

We begin by validating the accuracy of our finite-volume method (FVM) on a
Voronoi grid through comparison with the FEniCS/DOLFIN implementation,
which employs $P_2$--$P_1$ triangular finite elements (FEM).

We consider the following setup. The computational domain is a
rectangle $[-2,2]\times[-1,1]$ containing a circular obstacle of
radius $R_0=0.1$ centered at the origin, Fig.~\ref{fig:domain}.
A parabolic inflow profile is
prescribed at the left boundary, $x=-2$:
\begin{equation}
u_x(-2,y)=(1-y)(1+y),\qquad u_y(-2,y)=0,
\end{equation}
and the same velocity profile is imposed at the right boundary,
$x=2$. No-slip boundary conditions are applied on all remaining
boundaries. The fluid viscosity is set to $\mu=0.001$, and stationary
Stokes flow is considered.

\begin{figure}[htbp]
    \centering
    \begin{subfigure}[b]{0.48\textwidth}
        \centering
        \includegraphics[width=\textwidth]{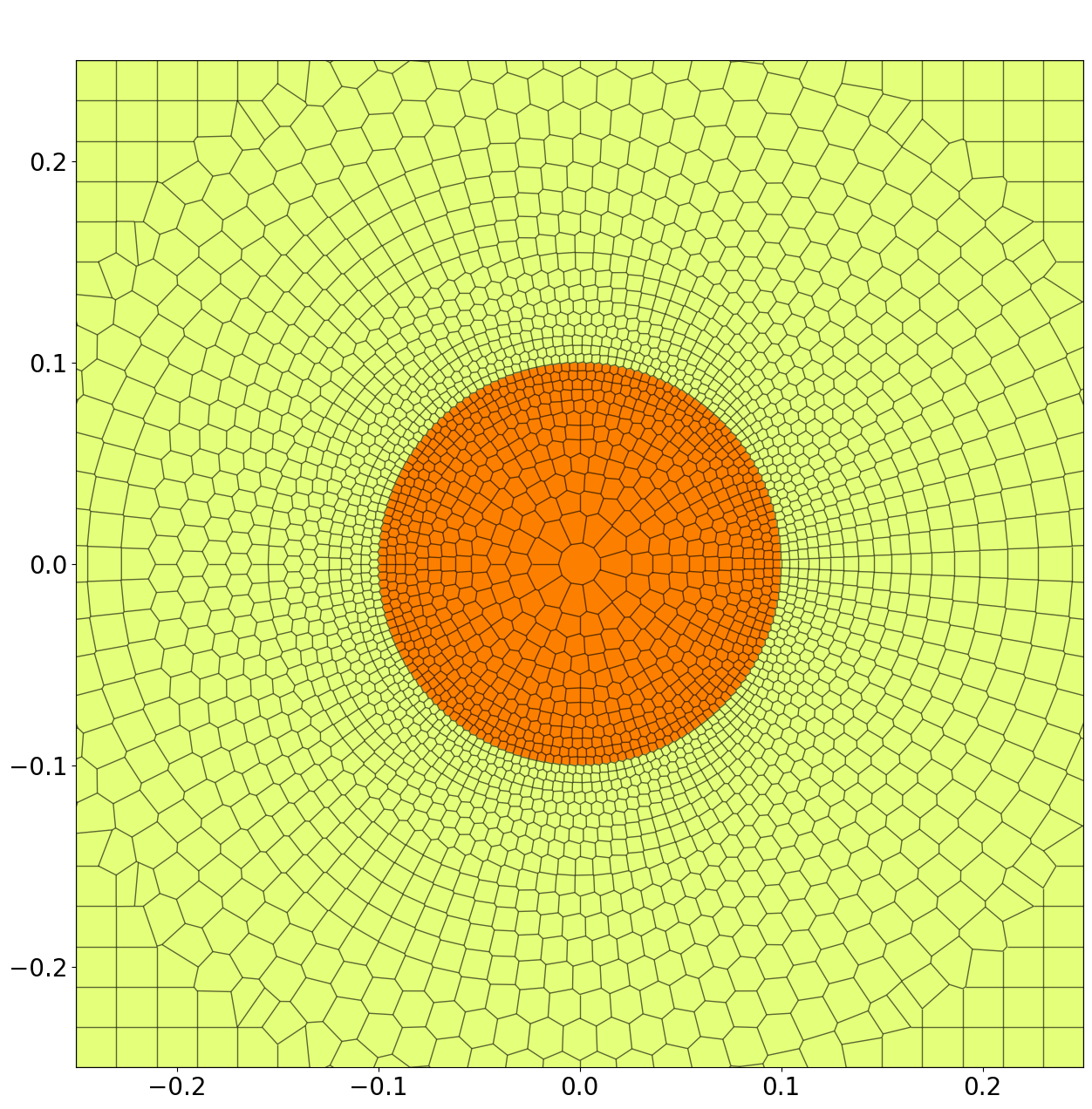}
        \caption{~}
    \end{subfigure}
    \hfill 
    \begin{subfigure}[b]{0.48\textwidth}
        \centering
        \includegraphics[width=\textwidth]{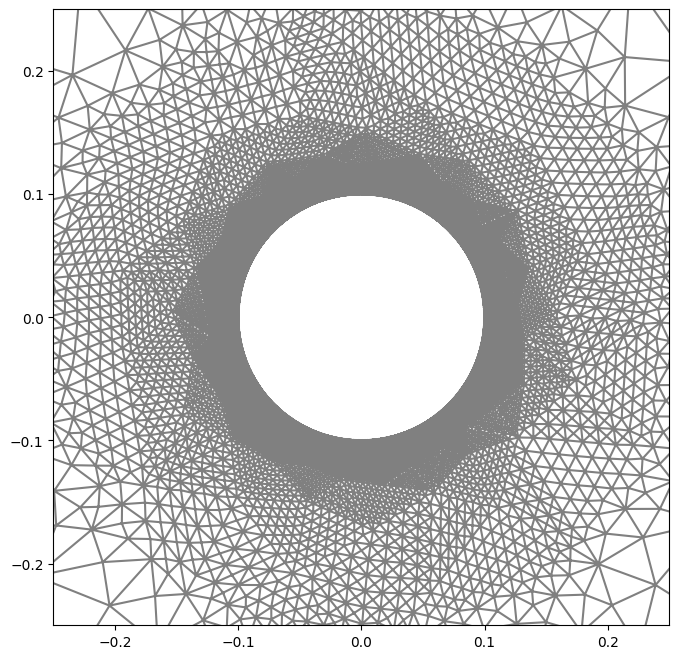}
        \caption{~}
    \end{subfigure}
    
    \caption{Voronoi and triangular grids near the obstacle.}
    \label{fig:vor_triang_grids}
\end{figure}

The Voronoi grid has a nominal resolution of $0.02$ away from the
obstacle and is smoothly refined towards its boundary. The obstacle
region is also discretized and included in the computational domain,
as illustrated in Fig.~\ref{fig:vor_triang_grids}(a). The resulting
grid consists of 22,605 cells. Within the obstacle region, the
parameter is set to $\alpha=10^6$ and zero outside, \eqref{eq:ns}

The triangular grid is refined locally near the obstacle boundary
using three levels of refinement, as shown in
Fig.~\ref{fig:vor_triang_grids}(b). The resulting mesh consists of
15,529 vertices and 29,980 triangles.

\begin{figure}[htbp]
    \centering
    \includegraphics[width=\textwidth]{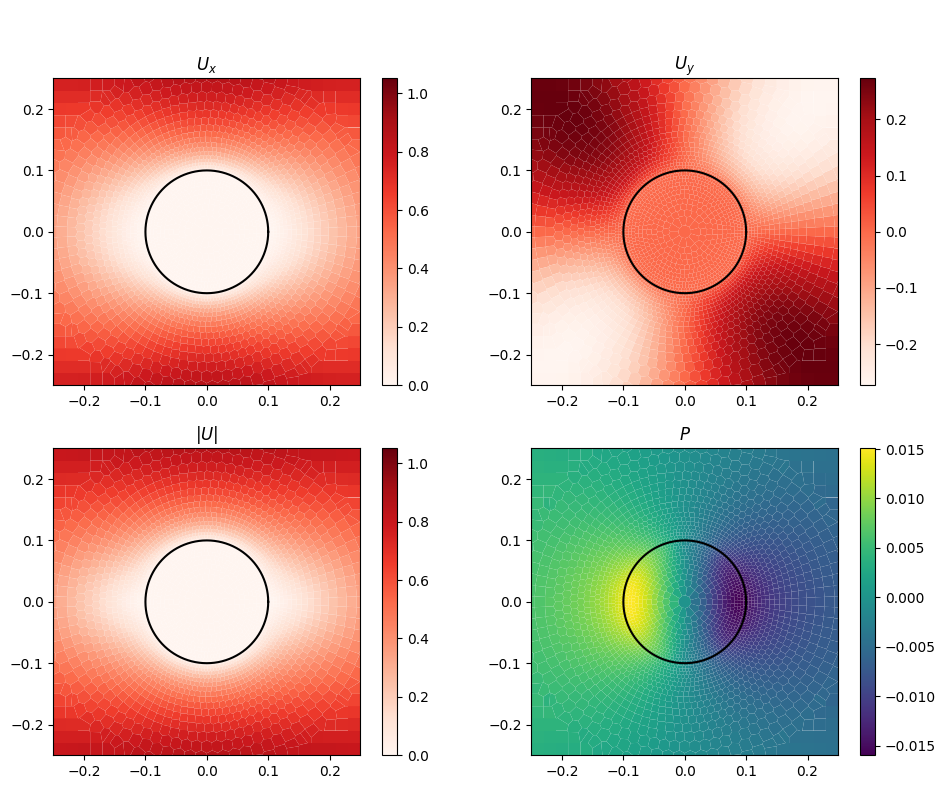}
    \caption{Velocity components, velocity magnitude, and pressure distributions
     near the obstacle for the FVM code.}
    \label{fig:fvm_pres_vel}
\end{figure}

\begin{figure}[htbp]
    \centering
    \includegraphics[width=\textwidth]{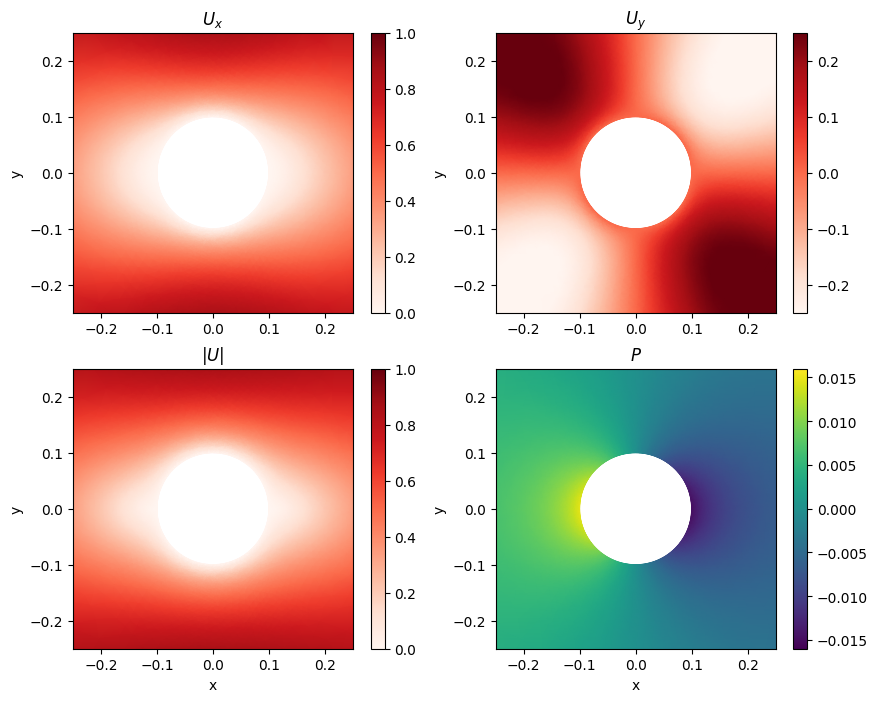}
    \caption{Velocity components, velocity magnitude, and pressure distributions 
    near the obstacle for the FEM code.}
    \label{fig:triang_pres_vel}
\end{figure}

Figures~\ref{fig:fvm_pres_vel} and~\ref{fig:triang_pres_vel} show the
velocity components and pressure fields in the vicinity of the
obstacle, obtained using the FVM and FEM implementations,
respectively. The results demonstrate excellent agreement between
the two methods, with closely matching velocity and pressure
distributions.

To provide a quantitative comparison, we also calculate the drag
coefficient $C_d$, defined in Eq.~\eqref{eq:c_d}. The FVM yields
$C_d=0.1981$, while the FEM gives $C_d=0.2001$. The relative
difference between the two values is therefore less than $1\%$.

These results demonstrate that the proposed finite-volume method
on a Voronoi grid reproduces the FEM solution with high accuracy,
both in terms of the local flow fields and the integrated drag
coefficient. This agreement provides a strong validation of the
numerical implementation and supports its use in the subsequent
numerical experiments.

\end{document}